\documentclass{midl}

\usepackage{bbold}
\usepackage{textcomp}
\jmlrvolume{-- Under Review}
\jmlryear{2027}
\jmlrworkshop{Full Paper -- MIDL 2027 submission}
\editors{Under Review for MIDL 2027}

\title[UnsupTissueFlow: Motion-guided Unsupervised Soft Tissue Segmentation]{UnsupTissueFlow: Motion-guided Unsupervised Soft Tissue Segmentation}

\midlauthor{\Name{Dennis N. Schneider\nametag{$^{1}$}} \orcid{0009-0000-3327-3599} \Email{dennis.schneider@tum.de}\\
\addr $^{1}$ Technical University of Munich, TUM School of Medicine and Health, TUM University Hospital rechts der Isar, Department of Surgery, Research Group MITI, Munich, Germany \\
\Name{Lars Wagner\nametag{$^{1}$}}\\
\Name{Daniel Rueckert\nametag{$^{2, 3}$}}\\
\addr $^{2}$ Technical University of Munich, TUM School of Medicine and Health, TUM University Hospital rechts der Isar, Chair for AI in Healthcare and Medicine Munich, Munich, Germany\\
\addr $^{3}$ Department of Computing, Imperial College London, London, UK\\
\Name{Dirk Wilhelm\nametag{$^{1}$}}\\
}

\begin{document}

\maketitle

\begin{abstract}
Understanding anatomical structures in surgical videos is essential for developing autonomous and semi-autonomous surgical systems. In colorectal surgery, the mobilization of the colon requires identifying and following anatomical tissue planes, which can be challenging to distinguish based on visual appearance alone.
While existing surgical segmentation approaches predominantly rely on manually annotated training data for anatomical segmentation or resort to instrument segmentation, this work investigates the potential of optical flow for unsupervised soft-tissue segmentation.
We propose a motion-guided segmentation pipeline that exploits pixel-wise apparent motion between consecutive laparoscopic video frames to identify tissue regions exhibiting characteristic movement and deformation patterns.
The proposed approach is evaluated on two surgical centers. Results demonstrate that optical flow can help delineate anatomical boundaries, with a decrease in HD95 by 5.18 percentage points on unseen centers compared to the state of the art.
These findings demonstrate the potential of motion-based unsupervised segmentation for identifying soft-tissue structures in laparoscopic videos and provide a foundation for large-scale motion-based unsupervised surgical scene understanding.
\end{abstract}


\section{Introduction}
Colorectal cancer is a major global health burden, with approximately 1.9 million new cases diagnosed worldwide in 2022 \cite{bray_global_2024}.
Surgical intervention plays a crucial role in potentially curative treatment, yet it is technically demanding and displays considerable variability in surgical workflows and intraoperative conditions \cite{madarasz_surgeon}.
A key step in colorectal surgery is mobilizing the colon and its mesentery along anatomically defined tissue planes, separating these structures from the relatively fixed retroperitoneum.
Surgically, this is part of the well-established mesocolic-mesorectal dissection principles, which are associated with increased survival rates \cite{dohrn_colorectal_2023}.
However, identifying these planes based on visual appearance alone can be challenging \cite{KOLBINGER2024106996}. In surgical practice, differences in tissue mobility and relative movement during manipulation provide important cues for identifying anatomical boundaries \cite{heald_holy_1988}. \\
In the field of computer vision, however, the potential of motion information remains largely limited to identifying detached, independently moving objects, such as vehicles and persons \cite{cascaded, videoseg_flow}.
The surgical domain has followed a similar trajectory, with optical flow primarily used to segment surgical instruments \cite{sestini_fun-sis_2023, LiuYan_MotionBoundaryDriven_MICCAI2025, opticalflow_nnu} as objects with defined shape and independent movement. Despite its surgical relevance, however, motion-based segmentation of anatomical tissue is comparatively underexplored. \\
In this work, we investigate pixel-wise motion as a complementary information modality for unsupervised soft tissue segmentation in laparoscopic videos. By leveraging optical flow, we aim to identify and delineate tissue structures based on their characteristic motion patterns under manipulation.

\section{Related Work}
Early surgical image segmentation was largely influenced by availability of public datasets and challenges. Noteworthy are datasets on biliary anatomy \cite{endonet} and surgical instruments \cite{Allan20192017RI} in robotic settings. Analogously, early work focused on robotic instrument segmentation under a fixed camera in robotic surgical cases, where surgical instruments exhibit distinctive visual characteristics, such as shape \cite{sestini_fun-sis_2023}, color \cite{doignon_real-time_2005}, and rigid motion \cite{LiuYan_MotionBoundaryDriven_MICCAI2025} patterns. Initially, supervised approaches leveraged these features to learn robust instrument representations from manually annotated surgical videos.
However, as pixel-level annotations introduce significant labeling effort, approaches that reduce or eliminate the need for manual annotations have attracted increasing attention. On purely visual grounds, recent approaches have incorporated pretrained foundation models, such as DINOv2 \cite{dinov2}, for affinity-based clustering of feature tokens \cite{amncutter}.
Further work leverages optical flow for guidance; notably, the early work FUN-SIS \cite{sestini_fun-sis_2023} uses optical flow and instrument-shape priors for label-free surgical instrument segmentation. Fully unsupervised pipelines like MF-TAPNet \cite{mftapnet} propagate predictions throughout videos. Following work used optical flow for instrument segmentation from pairwise video frames, building upon the motion variability between a rigid object moving in front of a static environment \cite{LiuYan_MotionBoundaryDriven_MICCAI2025}. \\
With motion being a thoroughly researched modality for rigid objects, soft tissue provides a fundamentally different problem. \\
Current research has concentrated on tracking tissue regions \cite{cartucho_surgt_2024}, with semantic segmentation being mostly reserved to supervised or semi-supervised approaches.
Zero-shot foundation models reliably predict tissue regions given correct prompts and achieve temporal consistency across videos \cite{surgisam2}. \\
Surgical practice involves interpreting soft-tissue movement caused by manipulation to identify tissue planes and structures \cite{heald_holy_1988}. The rationale behind this surgical practice is that anatomical compartments became coupled to each other during embryonic development, leaving a thin layer of connective tissue at the interface, which detaches when set under tension. This principle is common surgical practice and thus transferable across surgical centers and procedures. It is explored in this work for tissue segmentation in colorectal procedures. \\
 The main contributions of this work are:
\begin{itemize}
    \item A pipeline leveraging motion-cues for unsupervised soft tissue segmentation in colorectal procedures, called \textit{UnsupTissueFlow}.
    \item An generalization-study of the proposed approach on surgical video data from two different surgical centers.
    \item A recommendation of processing-steps for motion-guided segmentation pipelines on hand-held surgical videos.
\end{itemize}

\section{Methodology}
\textbf{Problem Definition.}
We assume a clinical setting of a standard laparoscopic surgery, where routinely a hand-held laparoscopic camera is being used.
The generated optical flow thus not only stems from tissue manipulation alone but also suffers from movement artifacts that a scene understanding model must handle.
Segmentation of the colon during the colon mobilization phase involves the pixel-wise separation of the organ and its mesentery from its surrounding environment.
As mesocolic dissection involves the careful separation of the colon from the retroperitoneum, we benchmark against the manually labeled delineation of the organ and choose the Hausdorff-Distance as the metric of dissection accuracy, representing the worst-case deviation from the perfect dissection line. 
In this setting, we train a model on unlabeled images and use optical flow and visual information to infer both instrument and soft-tissue masks as distinctly, but differently, moving objects in the abdomen, while retaining only the tissue segmentation for output.
\subsection{Data and Preprocessing}
\begin{figure}[htbp]
    \floatconts
    {fig:grasp-workflow}%
    {\caption{Workflow of tissue manipulation with the corresponding cleaned optical flow around a sample $f_t$. Tissue is being manipulated in order to cut along the moving tissue. The center of the image shows the main region of interest.}}%
    {\includegraphics[width=1\linewidth]{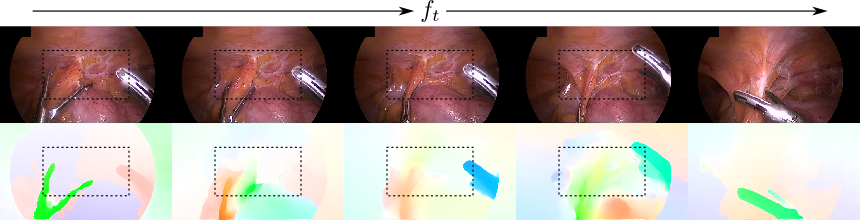}}
\end{figure}
During the colon mobilization phase, we encounter numerous instrument-tissue interactions from which we sample neighboring frames for optical flow calculation. See Fig.~\ref{fig:grasp-workflow} for reference.
We choose a representative frame $f_t$ for each interaction at timestamp $t$ (in seconds), in which the grasping instrument is fully closed around the tissue and an initial retracting motion is visible.
In order to avoid frame-specific motion bias, we further sample frames 0.2 seconds and 0.4 seconds before the grasping action
, yielding frames where the tissue is being approached or the instrument is moving predominantly. \\
Due to clinical variations, multiple different recording devices have been used for acquiring the surgical videos, leading to a diverse set of frame rates, resolutions and color depth. The employed datasets thus have a broad representation of visual and optical flow features. \\
Specifically, we employ two datasets from two different clinical centers to evaluate the approach. The first is a private in-house dataset from the TUM Klinikum Rechts der Isar collected under the ethical approval from the associated ethics committee of the hospital (approval number: 337/21 S), consisting of 54 surgical interventions of sigmoid resections. It consists of 1780 samples. \\
The second dataset is part of the public Heidelberg Colorectal dataset \cite{heico2021}, comprising 30 colorectal surgeries. We re-annotated the instrument-tissue interactions in 10 sigmoid resections and 10 rectal resections and extracted 517 samples. \\
The diverse set of data sources leads to input resolutions of $1920 \times 1080~px$, $720 \times 576~px$ and $960 \times 540~px$. We adjust to such variations by resizing images based on their resolution and cropping them to $384 \times 384~px$ to maintain consistent image fractions in the model pipeline.
While implementations of instrument-segmentation papers commonly use bilinear interpolation for downsampling of the optical flow \cite{agsd, LiuYan_MotionBoundaryDriven_MICCAI2025}, we employ area-based interpolation, which retains important low intensity features of the optical flow.
The optical flow intensity is scaled by its frame-wise maximum.

\subsection{UnsupTissueFlow Framework for Unsupervised Soft Tissue Segmentation}
\begin{figure}[htbp]
    \floatconts
    {fig:arch}%
    {\caption{Overview of the proposed UnsupTissueFlow architecture. During training, a motion estimator (RAFT) generates an optical flow. A segmentation network learns a mask that both reconstructs the flow and adheres to visually similar features using a frozen DINOv2 model.}}%
    {\includegraphics[width=1\linewidth]{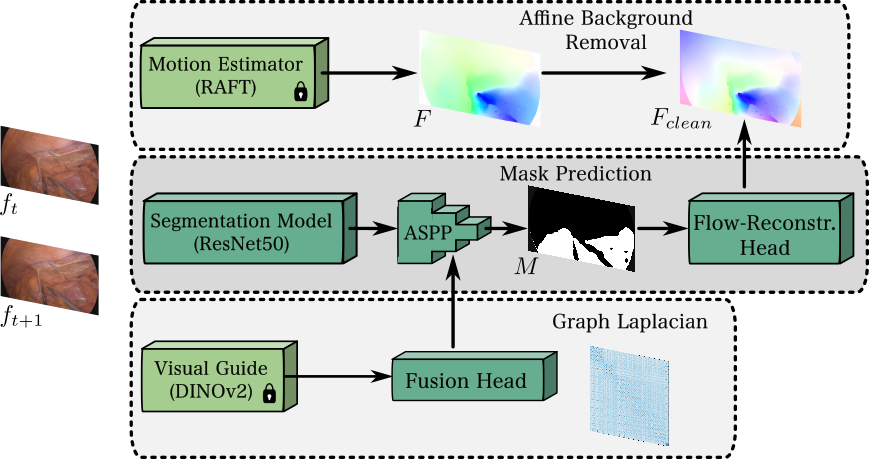}}
\end{figure}
See Fig.~\ref{fig:arch} for an overview of the proposed UnsupTissueFlow framework.
We adopt the architecture from \cite{LiuYan_MotionBoundaryDriven_MICCAI2025} as the segmentation backbone, combining a learned optical flow reconstruction module with a segmentation module. 
We adapt the segmentation module by fusing features from multiple feature levels and appending Atrous Spatial Pyramid Pooling (ASPP) for the extraction of motion features at multiple granularities.
The output is a soft mask assignment $M_c(p)$ in \textit{C} channels at pixel location $p \in \mathbb{R}^2$.
The segmentation module is guided by the optical flow $F(p) \in \mathbb{R}^2$ estimated by a frozen RAFT model \cite{teed2020raft}.
We make this guidance robust to camera jitter by approximating the global camera motion $F_{bg}(p) = A (p) + b$ with an affine model and use the cleaned optical flow $F_{clean} = F - F_{bg}$.
The flow-reconstruction head then accumulates the learned mask to reconstruct the optical flow $\hat{F}(p) = \sum_{c=1}^{C}M_c(p)\hat{F}_c(p)$, where $\hat{F}_c(p)$ is a learned affine model and residual. \\
We focus the loss on regions with large changes in optical flow direction and magnitude, consistent with tissue deformation behavior.
For this purpose, let an optical flow vector $F(p)$ be denoted as its $\mathrm{arctan2}$,
\begin{equation}
    \theta(p) = \mathrm{arctan2}(F(p))
\end{equation}
and let $\mathrm{div}(p)$ be the divergence of the optical flow field in pixel $p$.
We gather optical flow differences in both angular difference and flow divergence as follows:
\begin{equation}
    \delta(p) = \max_{n_p \in \mathcal{N}(p)} \left( \lVert \theta(p) - \theta(n_p) \rVert + \alpha \cdot \mathrm{div} F(p) \right)
\end{equation}
We empirically set the loss weight $w(p) = 1$ if $\delta(p) > \tau$ and $0.1$ otherwise.

\begin{equation}
    \mathcal{L}_{warp} = \sum_p w(p) \lVert F_{clean}(p) - \hat{F}(p) \rVert_2^2
\end{equation}

\noindent Since optical flow alone is noisy and imprecise \cite{LiuYan_MotionBoundaryDriven_MICCAI2025}, we add a frozen DINOv2 model \cite{dinov2} to define a within-channel visual consistency loss, encouraging pixels assigned to the same channel to have similar appearance features $z(p)$. For each channel \textit{c}, a mask-weighted feature centroid is computed as follows.
\begin{equation}
\mu_c = \frac{\sum_p M_c(p)\,z(p)}{\sum_p M_c(p)+\epsilon},
\end{equation}
The loss then penalizes, for each pixel, the cosine distance between its feature and the channel's centroid, weighted by the strength of the pixel's current assignment to the channel. \\
Furthermore, following the work by \cite{shi2000normalizedcut}, we define a patch-wise similarity graph out of the $48\times48$ DINOv2 token grid.
\begin{equation}
W_{ij} =
\begin{cases}
\max\!\big(0,\ \cos(f_i,f_j)\big) & i\neq j,\\[2pt]
0 & i=j,
\end{cases}
\end{equation}
Patches with similar appearance are strongly connected, and dissimilar patches are disconnected. We scale the affinity matrix $W$ to the source resolution and, after a learnable 1D convolution, concatenate the learned similarity features with the segmentation model's features using a zero-initialized fusion approach, stabilizing learning to prioritize visually similar regions first. \\
This approach, which combines sharp boundary signals and interprets distinct shapes, enables the model to identify distinct regions in noisy flow and images.

\section{Experiments and Results}
\subsection{Experimental Setup}
We evaluate our methods on two datasets from two surgical centers, each split into 5 folds to study both inter-center and intra-center generalization.
With 20\% of surgeries being held out for testing, the remaining data is subdivided into a training set and a validation set. The latter comprises 6.25\% of the data, sampled from diverse surgeries spanning roughly 50\% of available procedures. \\
The evaluated model was trained with the Adam optimizer (learning rate $1e-4$), a polynomial learning-rate scheduler, a batch size of 8, and early stopping after at most 80 epochs. The DINO graph fusion module uses a 32×32 token grid and 10 eigenvectors. The ASPP operates on feature channels [256, 512, 1024, 2048]. The final model was selected as the best-performing model on the validation set based on IoU. \\
For evaluation of soft tissue segmentation, we mainly focus on the deviation between the predicted mask outline $\partial \hat{M}$ and the expected outline $\partial M$, using the Hausdorff distance $\textrm{HD}$, with $d(\cdot,\cdot)$ being the Euclidean distance.
\begin{equation}
    \textrm{HD}(\partial \hat{M},\partial M) = \max\left\{\, \sup_{\hat{m} \in \partial \hat{M}} \inf_{m \in \partial M} d(\hat{m},m),\; \sup_{m \in \partial M} \inf_{\hat{m} \in \partial \hat{M}} d(m,\hat{m}) \,\right\}
    \label{equ:hausdorff}
\end{equation}
Due to the outlier sensitivity of the Hausdorff distance, we employ $\textrm{HD95}$, which reports the 95th percentile of segmentation deviation rather than the maximum. Since the camera is hand-operated and thus focusing the relevant part in the center of the image, this region is of high clinical importance. We thus also evaluate the $\textrm{HD95@Center}$, reporting the same metric in the 50\% center crop of the input image to assess accurate region-of-interest delineation.
Due to diverse input resolutions, we normalize the Hausdorff Distance values by the respective image diagonal. \\
Due to lack of unsupervised surgical tissue segmentation baselines, we evaluate model performance by benchmarking against unsupervised segmentation models of surgical instruments.
We denote the motion-boundary driven instrument-segmentation model \cite{LiuYan_MotionBoundaryDriven_MICCAI2025} as \textit{Boundary}. Furthermore, we evaluate against the state-of-the-art unsupervised instrument segmentation model \textit{AMNCutter} \cite{amncutter}, which employs a graph-cutting scheme similar to this work.
Additionally, the general-purpose semi-supervised pipeline \textit{UniMatch} \cite{unimatch} is used, with either 10\% or 20\% of the frames annotated.

\subsection{Results}
The experiments are split into two settings. We first evaluate the inter-center performance of our approach. See Table~\ref{tab:within_centers} for the results of the 5-fold cross-validation.
While AMNCutter achieves a higher mean intersection over union (mIoU), our approach consistently yields better object delineation, as measured by the 95th percentile of the Hausdorff Distance. By focusing on the surgically relevant image-center in \textit{HD95@Center}, we can observe further gains in tissue delineation with our approach.
Results are consistent across both datasets, while both AMNCutter and UnsupTissueFlow benefit from the increased sample count in the larger TUM dataset. 
The baseline instrument segmentation model \textit{Boundary} and the semi-supervised \textit{UniMatch} struggle to delineate the tissue and often fail completely, resulting in a very high standard deviation. \\

\begin{table}[htbp]
\floatconts
    {tab:within_centers}%
    {\caption{The results of the soft tissue segmentation task averaged over 5 folds, trained on 4 folds and tested on the held-out fold.}}%
    {\begin{tabular}{cccccccc}
        \hline
        Experiment & Model & mIoU\,$(\uparrow)$ & HD95\,$(\downarrow)$ & HD95@Center\,$(\downarrow)$ \\
        \hline
        TUM\,$\rightarrow$\,TUM & Boundary & $68.11 \pm 2.97$ & $12.49 \pm 3.77$ & $9.83 \pm 2.87$ \\
        & UniMatch (10\%) & $58.68 \pm 4.49$ & $13.09 \pm 8.18$ & $13.22 \pm 6.38$ \\
        & UniMatch (20\%) & $63.90 \pm 5.43$ & $11.76 \pm 8.17$ & $12.63 \pm 7.83$ \\
        & AMNCutter & $\textbf{74.56} \pm \textbf{1.93}$ & $\underline{9.10 \pm 5.35}$ & $\underline{7.75 \pm 2.01}$ \\
        & UnsupTissueFlow & $\underline{72.87 \pm 4.82}$ & $\textbf{8.27} \pm \textbf{1.19}$ & $\textbf{5.21} \pm \textbf{2.05}$ \\
        \hline
        Heidb.\,$\rightarrow$\,Heidb. & Boundary & $62.33 \pm 2.36$ & $15.81 \pm 9.75$ & $11.10 \pm 6.21$ \\
        & UniMatch (10 \%) & $50.64 \pm 5.41$ & $27.54 \pm 31.53$ & $20.97 \pm 16.19$ \\
        & UniMatch (20 \%) & $53.33 \pm 6.36$ & $25.19 \pm 24.91$ & $17.44 \pm 13.25$ \\
        & AMNCutter & $\textbf{69.73} \pm \textbf{3.09}$ & $\underline{9.48 \pm 1.29}$ & $\underline{7.73 \pm 5.48}$ \\
        & UnsupTissueFlow & $\underline{63.97 \pm 4.58}$ & $\textbf{9.26} \pm \textbf{1.80}$ & $\textbf{6.81} \pm \textbf{5.75}$ \\
        \hline
    \end{tabular}
    }
\end{table}

\noindent The second experimental setting involves training on the entire dataset from a surgical center and evaluating on an unseen center. See Table~\ref{tab:between_centers} for the results. Similarly to the first setting, we see both AMNCutter and UnsupTissueFlow outperforming.
The domain gap between centers worsens the HD95 and noticeably increases the standard deviation between folds. In this setting, however, the performance gap between UnsupTissueFlow and the vision-only AMNCutter is much larger, demonstrating the optical flow modality's improved learning behavior and generalization. \\
The training results of the benchmarked models are visualized in Fig.~\ref{fig:results}.
The high standard deviation of the UniMatch model is explained by its complete failure cases. While the instrument is generally well-excluded, finding features to delineate the soft tissue often fails, resulting in overly optimistic segmentations or no segmentation at all.
The AMNCutter being the closest competitor shows good general segmentation performance, however tends to struggle with fine-grained tissue boundaries. For instance, the predictions in columns D and E are missing large chunks of the soft tissue, whereas our approach is more consistent with tissue compactness.
Column A shows a failure mode of the proposed approach, failing to connect the tissue behind to the more illuminated tissue in front.
\begin{table}[htbp]
    \floatconts
    {tab:between_centers}%
    {\caption{The results of the soft tissue segmentation task averaged over 5 folds, trained on one center and tested on the other center.}}%
    {
    \begin{tabular}{ccccccc}
        \hline
        Experiment & Model & mIoU\,$(\uparrow)$ & HD95\,$(\downarrow)$ & HD95@Center\,$(\downarrow)$ \\
        \hline
        TUM\,$\rightarrow$\,Heidb. & Boundary & $62.58 \pm 3.50$ & $18.16 \pm 11.18$ & $15.61 \pm 7.63$ \\
        & UniMatch (10\%) & $49.19 \pm 13.21$ & $22.86 \pm 9.48$ & $19.17 \pm 5.50$ \\
        & UniMatch (20\%) & $55.06 \pm 6.79$ &  $20.64 \pm 11.89$ & $18.16 \pm 7.76$ \\
        & AMNCutter & $\textbf{74.04} \pm \textbf{1.05}$ & $\underline{15.55 \pm 11.79}$ & $\underline{9.21 \pm 4.10}$ \\
        & UnsupTissueFlow & $\underline{66.94 \pm 4.05}$ & $\textbf{8.80} \pm \textbf{3.71}$ & $\textbf{6.39} \pm \textbf{3.32}$ & \\
        \hline
        Heidb.\,$\rightarrow$\,TUM & Boundary & $61.88 \pm 1.84$ & $16.58 \pm 7.33$ & $12.47 \pm 8.81$ \\
        & UniMatch (10 \%) & $48.93 \pm 4.80 $ & $18.79 \pm 5.61 $ & $12.37 \pm 5.44$ \\
        & UniMatch (20 \%) & $50.66 \pm 5.21 $ & $17.35 \pm 5.57$ & $12.63 \pm 5.59$ \\
        & AMNCutter & $\textbf{68.90} \pm \textbf{2.00}$ & $\underline{13.55 \pm 9.65}$ & $\underline{10.72 \pm 5.41}$ \\
        & UnsupTissueFlow & $\underline{63.80 \pm 4.79}$ & $\textbf{9.95} \pm \textbf{1.91}$ & $\textbf{8.27} \pm \textbf{4.96}$ \\
        \hline
    \end{tabular}
    }
\end{table}
To justify the architectural decisions and gather insights into motion information for tissue segmentation, we conduct an ablation study on the core mechanisms of our approach. See Table~\ref{tab:ablation} for reference. We see the largest drop in both $\mathrm{HD95}$ and $\mathrm{HD95@Center}$ when ablating the visual DINOv2 feature concatenation. The visual features thus help the model identify soft tissue throughout the image. The second-highest impact occurs from ablating the affine background flow removal. Especially the $\mathrm{HD95@Center}$ is affected by this change, showing the positive effect of the optical flow component to the surgical region of interest.
\begin{table}[htbp]
\floatconts
    {tab:ablation}
    {\caption{Ablation results of multiple components from the proposed architecture relative to the full model.}}
    {\begin{tabular}{cccccc}
            \hline
            Model Ablation & HD95 $(\downarrow)$ & HD95@Center $(\downarrow)$ \\
            \hline
            \textminus\,DINOv2 Consistency Loss & +0.19 & +0.44 \\
            \textminus\,DINOv2 Patch Features & +1.37 & +1.55  \\
            \textminus\,Background Flow Removal & +0.48 & +1.54 \\
            \hline
        \end{tabular}
    }
\end{table}
\begin{figure}[htbp]
\floatconts
    {fig:results}
    {\caption{Representative soft tissue-predictions with common success and failure cases sampled across all folds of the TUM-dataset, when trained on the held-out 4 folds.}}
    {\includegraphics[width=\linewidth]{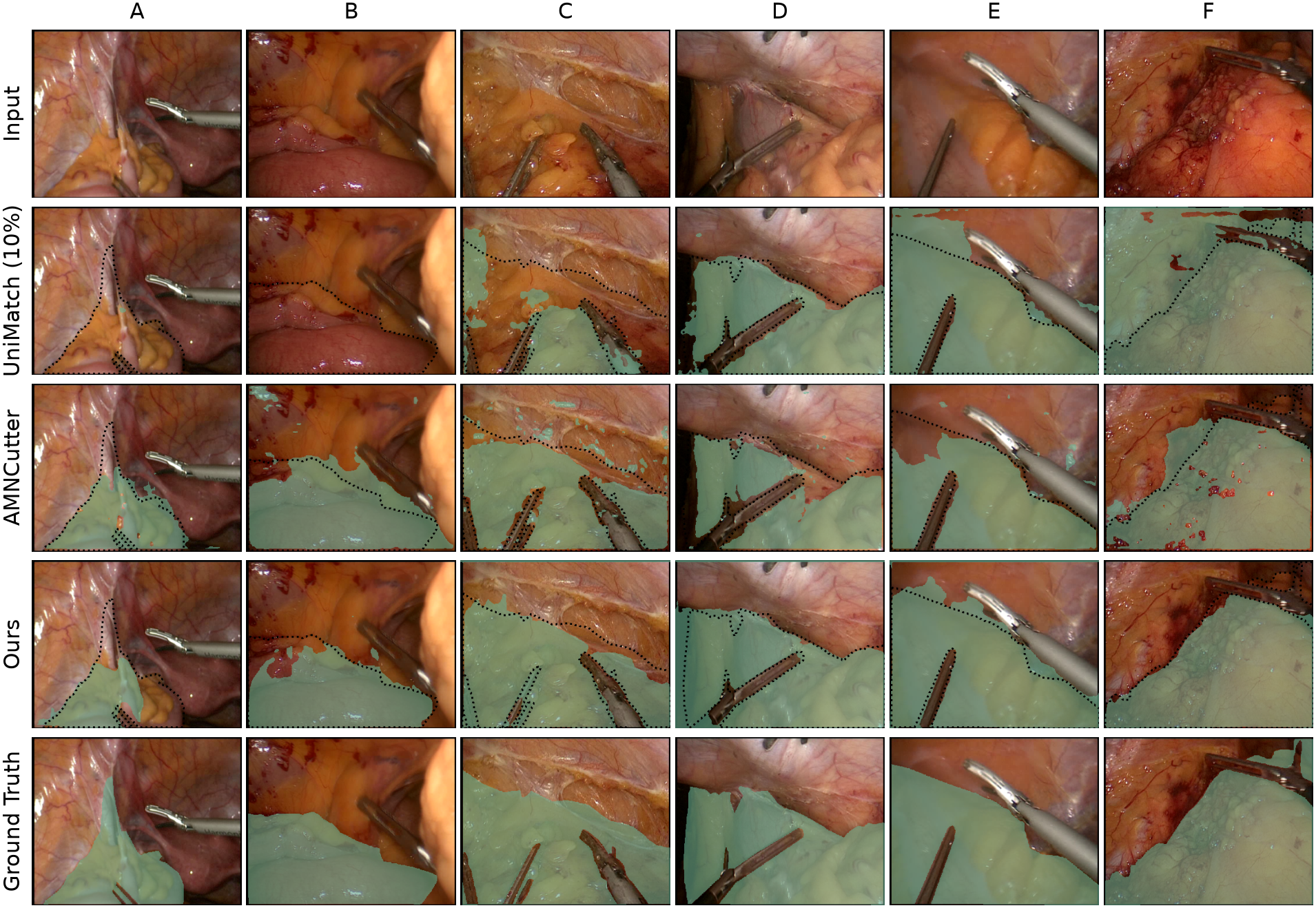}}
\end{figure}

\section{Conclusion}
We present a framework for unsupervised segmentation of deforming tissue during the colon mobilization phase of a colorectal surgery.
Furthermore, we gather several processing components to preserve and interpret low-amplitude optical flow signals.
By combining motion-aware segmentation with learned visual consistency information, we obtain clinically relevant soft-tissue segmentations.
Our results show more precise tissue delineation performance than state-of-the-art unsupervised segmentation models and extend the field beyond unsupervised instrument segmentation to unsupervised tissue segmentation. We show that the proposed model outperforms both within-center and across-center benchmarks, thereby leveraging motion cues to obtain a robust representation of the tissue. \\
The presented approach, which combines visual and motion-dependent features, fails when one component strongly contrasts with the other. We see an increase in object delineation capability near the image's center, where the optical flow yields the richest information. At the same time, we see lighting changes within the image to limit object segmentation capability.
We expect these failure modes to be resolved with more data, as the approach performed better on the larger TUM dataset than on the smaller Heidelberg dataset.

\clearpage
\midlacknowledgments{We would like to thank the students who contributed with their ideas and programming skills, Tianming Zhang and Chenyang Yu.\\
This work has been funded by the Bavarian Collaborative Research Program (BayVFP) under der Funding Line Digitization under Grant DIK-2406-0025.}

\bibliography{bibliography}

\appendix

\end{document}